\documentclass[10pt,conference,letterpaper]{IEEEtran}

\IEEEoverridecommandlockouts

\usepackage{cite}
\usepackage{amsmath,amssymb,amsfonts}
\usepackage{booktabs}
\usepackage{graphicx}

\usepackage{textcomp}
\usepackage{xcolor}
\usepackage{bm}
\usepackage{float}
\usepackage{algorithm}
\usepackage {algpseudocode}
\usepackage{algorithmicx}
\usepackage{wrapfig}
\usepackage{balance}
\usepackage{caption}
\usepackage{subcaption}
\usepackage{colortbl}
\usepackage[normalem]{ulem}
\usepackage{comment}
\usepackage{multirow}   
\usepackage{makecell}   

\def\endthebibliography{%
	\def\@noitemerr{\@latex@warning{Empty `thebibliography' environment}}%
	\endlist
}
\def\BibTeX{{\rm B\kern-.05em{\sc i\kern-.025em b}\kern-.08em
		T\kern-.1667em\lower.7ex\hbox{E}\kern-.125emX}}

\AddToHookNext{shipout/foreground}{%
  \put(0,-10mm){%
    \makebox[\paperwidth][c]{%
      \parbox[t]{\textwidth}{\centering\normalfont\footnotesize
        This work has been submitted to the IEEE for possible publication.\\
        Copyright may be transferred without notice, after which this version may no longer be accessible.%
      }%
    }%
  }%
}
\date{}	

\begin{document}

\title{O-JARA: O-RAN-centric Joint Admission Control and Resource Allocation for Service-level Guarantee}


\author{
	\IEEEauthorblockN{Minkwon Lee, Byeongjin Kim, Seokwoo Choi, and Hyoil Kim\textsuperscript{*}}
	\IEEEauthorblockA{
		\textit{Dept. of Electrical Engineering} \\
		Ulsan National Institute of Science and Technology \textit{(UNIST)}, South Korea\\
		Email: \{minkwon1114, alt30, csw2055, hkim\}@unist.ac.kr
		}
    \thanks{*Hyoil Kim is the corresponding author.}
}

\pagenumbering{gobble}	

\maketitle

\begin{abstract}
The emerging 6G network is expected to support strict per-user Quality-of-Service guarantee according to the service-level agreement (SLA). 
For this, it seems promising to exploit the AI-native O-RAN architecture, due to its ability to jointly allocate radio and computational resources to User Equipments (UE).
Without careful per-UE control, however, it is not trivial to realize the goal of achieving the service-level guarantee.
For instance, aggressively admitting UEs could violate SLA due to the constrained resource, whereas conservative admission may diminish the network operator's revenue, implying that UE admission control (AC) and resource allocation (RA) should be coupled.
To address such a joint optimization problem, we propose O-JARA, a novel hierarchical reinforcement learning (HRL) framework deployable as an xApp in O-RAN. 
O-JARA is a two-level HRL, where the high-level AC agent determines per-class admission ratios thus avoiding the curse of dimensionality, while the low-level RA agent dynamically allocates per-user joint resources utilizing its neural network parameter sharing.
Our extensive evaluations
demonstrate that O-JARA can significantly enhance the total service revenue while meeting a satisfactory level of SLA guarantees against four baselines and two ablation-based O-JARA's variants.

\end{abstract}


\section{Introduction}
\label{sec:intro}
ITU IMT-2030 \cite{ITURM2160} envisions 6G mobile networks to deliver sub-millisecond latency, orders-of-magnitude higher throughput compared to 5G, and native support for compute-intensive workloads at the network edge.
These capabilities are essential for applications that simultaneously demand high throughput, low latency, and real-time computation, such as extended reality (XR), digital twin, haptic communications, etc. 
In addition, their coexistence under shared radio resources introduces fundamental trade-offs between throughput, latency, and reliability that current resource management frameworks have yet to fully resolve \cite{IEEETCOM2021, IEEEAccess2018}.

In such a vein,
a core ambition of 6G is to guarantee per-user quality-of-service (QoS) 
rather than merely optimizing the aggregate network-level performance \cite{IEEENetwork2022}.
Realizing the goal, however, 
demands a novel user- and service-centric RAN architecture in which holistic resource allocation (RA) decisions should be tailored to each user's requirements in real time.
For this, O-RAN (Open RAN) and AI-RAN are considered promising, 
as they can provide a programmable and AI-driven control plane such as near-RT RIC (RAN Intelligent Controller)
where third-party control logic can be deployed (e.g., xApps) and executed  \cite{IEEESAT2023}. 

Moreover, 6G architectures are expected to co-locate computing capability at the network edge (e.g., gNB), thus enabling allocation of radio-compute combined resources to each user equipment (UE) \cite{airanalliance2024, sktathena2024}, 
where radio and compute resources become complementary to each other in achieving guaranteed service performance.
For instance, when a resource-constrained UE offloads its real-time task to the gNB for boosted performance, the end-to-end (E2E) latency includes two-way transmission delays (UE to gNB, gNB to UE) and computation delay (at the gNB).
Then, degraded channel quality may lead to an increased transmission latency, which can be compensated by allocating more compute resources at gNB to speed up edge computation so as to maintain the E2E latency bounded as directed by service-level agreement (SLA).
%

Accordingly,
admission control (AC) and RA become inherently coupled:  admitting too many users degrades per-user resource availability and thus easily violates SLAs, while overly conservative admission may waste resources. 
Due to such tight interplay, sequential optimization of AC and RA becomes suboptimal \cite{IEEETSC2024}. 
Joint AC and RA control also needs to consider the mobile network operator's perspective: how to maximize the revenue when serving UEs with various pricing classes, 
while guaranteeing their QoS requirements as contracted by SLA.
Considering that revenue can be only earned when SLA is satisfied,
it is particularly detrimental to fail higher-tier UEs (who are paying more but requesting more resources) among the admitted users, since it may yield zero revenue while squandering more resources.
To prevent such adverse outcomes, an optimal mix of admitted users must be constantly evaluated against time-varying channel conditions, dynamic resource occupancy, etc. 
As a result, there is a strong motivation to adopt learning-based approaches because capturing such highly dynamic, multi-dimensional dependencies is generally intractable using conventional 
techniques \cite{IEEECommag2019, IEEECommag2021}.

Prior work largely addressed AC and RA in isolation, or coupled them without exploiting the causal structure between the two.
\cite{Infocom2017} 
modeled slice admission as a semi-Markov decision process and derived both an optimal value-iteration policy and an adaptive Q-learning policy to maximize the 
revenue; however, the resources associated with a slice request are granted as a fixed bundle at admission and never re-optimized. 
\cite{JCn2025} considered joint offloading and resource allocation for MEC via Lyapunov optimization, but without incorporating admission control.
\cite{IEEETMC2025} deployed an inter-slice scheduler as an O-RAN xApp to minimize SLA violations under partial observability, yet the scheduler cannot regulate the offered load as much as it is subsequently required to serve.
\cite{IEEETCCN2022} 
jointly allocated radio and cache resources across slices via deep transfer reinforcement learning (RL), but it operates at the slice granularity with a rule-based intra-slice allocator.
%
On the other hand, 
\cite{IEEETNSM2023} coordinated AC and virtual network embedding using two cooperating DRL agents, and reported that a single agent trained on a shaped joint reward converges to a policy biased toward good admission but poor embedding, which is a direct evidence that a monolithic reward conflates the two decisions.
Their admission decisions, however, are made for broad slice requests rather than individual users, relying on coarse per-slice priorities instead of strict per-user SLAs. 

To overcome the limitations stated above, we propose a novel framework called O-JARA, an O-RAN driven framework, that jointly optimizes AC and RA to maximize operator revenue under per-class SLA constraints, based on the concept of hierarchical reinforcement learning (HRL). 
While HRL has recently been proven effective in decomposing intertwined network optimization tasks, such as decoupling long-term inter-slice bandwidth allocation from short-term intra-slice MAC scheduling \cite{IEEETCOM2025}, its application to joint UE AC and RA with heterogeneous per-user SLA classes and tightly coupled radio-compute resources remains largely unexplored.


In our HRL framework, the high-level \emph{AC agent}
decides \textit{who} enters the service, thus determining the set of users 
for the low-level agent to deal with.
We design the AC agent to operate with class-wise parameters (e.g., per-class admission probability/ratio),
which benefits from fixing its state and action space dimension, independent of 
the time-varying number of pending requests.
Then, the low-level \emph{RA agent} 
determines \textit{how much} radio and compute resources each admitted user receives. 
Such inter-level decomposition enables separate credit assignment with reward horizons matched to each agent's decision scope: the RA agent receives an immediate per-step reward reflecting the QoS attained under its allocation, whereas the AC agent is evaluated through a reward tied to whether each admitted user would ultimately experience satisfied SLA upon service completion.
%

This paper's main contributions are three-fold: 
\begin{itemize}
  \item We formulate the multi-class joint AC-RA problem for O-RAN-centric 6G networks as a two-level Markov decision process (MDP) that captures the causal coupling between class-differentiated admission decisions and per-user radio/compute RA.
  \item We propose O-JARA, an HRL framework deployable as an xApp in the near-RT RIC, where the AC agent controls per-class admission ratios and the RA agent allocates per-user radio and computing resources. 
  \item We conducted extensive simulations comparing O-JARA against four baselines along with two ablation studies, showing that our joint learning achieves the highest revenue efficiency and per-class contract achievement.
\end{itemize}

The rest of this paper is organized as follows.
Section~\ref{sec:sysmodel} presents the system model.
Section~\ref{sec:prob} formulates joint AC-RA optimization as a constrained revenue maximization problem.
Section~\ref{sec:ojara} presents our proposed O-JARA HRL framework, and
Section~\ref{sec:eval} benchmarks O-JARA against four baselines and presents two ablation studies.
Finally, Section~\ref{sec:conclusion} concludes the paper with future directions.


\section{System Model}
\label{sec:sysmodel}
\begin{figure*}[!t]
    \centering
    \includegraphics[width=0.75\textwidth]{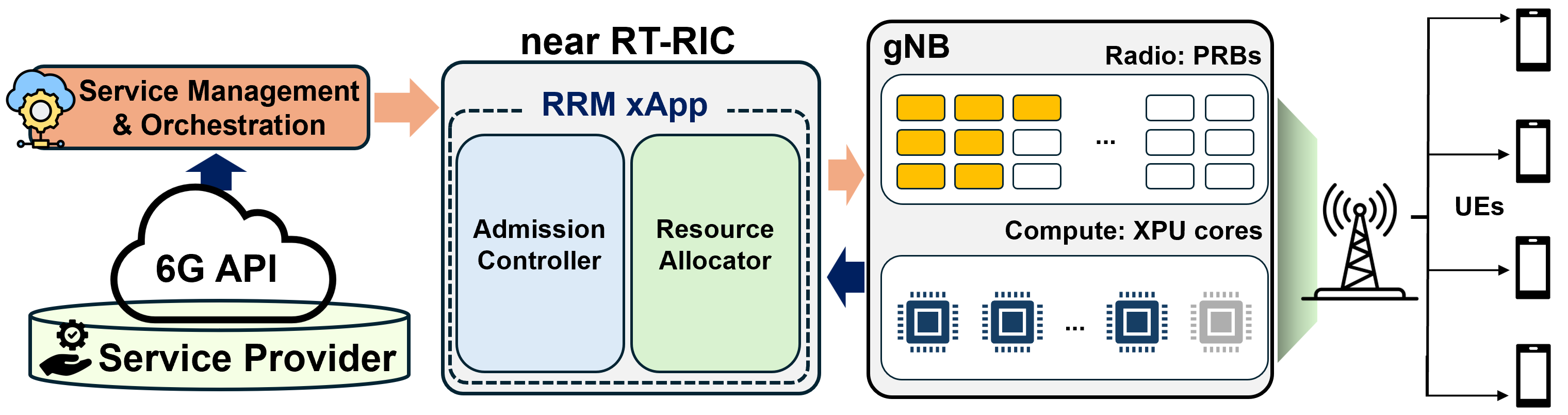}
    \captionsetup{justification=centering}
    \caption{The proposed system architecture}
    \label{fig:arch}
\end{figure*}

This section elaborates the system model and assumptions considered throughout the paper.

\subsection{Network and Service Provisioning Architecture}
\label{sec:sysmodel:arch}

We consider a 6G network built upon AI-RAN and O-RAN architectures where
each gNB is compute-enabled to serve multiple UEs with heterogeneous service requirements.
%
The gNB is assumed to be equipped with
embedded superservers (e.g., Nvidia GH200 \cite{nvidia2023}) to co-locate high-performance computing capabilities directly alongside baseband processing units.
Then, 
the near-RT RIC can host deep learning models as an xApp for intelligent radio resource management (RRM).
To drive the RRM logic, the gNB continuously monitors network conditions and reports fine-grained telemetry data, such as per-UE key performance indicators (KPIs) and real-time resource utilization, to the near-RT RIC via the E2 interface.

Upon computing optimal AC and RA policies, the intelligent RRM xApp enforces the generated decisions by guiding the Radio Resource Control (RRC) layer of the gNB.
Specifically, the RRM xApp dynamically regulates Radio Admission Control (RAC) for incoming connection requests and modifies RA patterns through E2 control service \cite{ORANWG32026}, while maintaining E2E coordination with the 5G Core (5GC) via standard interfaces, referred to as \emph{admission controller} and \emph{resource allocator} as illustrated in Fig.~\ref{fig:arch}.
Operating within the near-RT RIC's control loop periodicity of 10 ms to 1s \cite{IEEESAT2023}, this intelligent RRM dynamically optimizes the QoS for numerous UEs across multiple gNBs.
Furthermore, a single decision step in the system is defined by the operational execution frequency of the RRM xApp, ensuring synchronized resource updates across both the radio and computing domains.

Powered by the softwarized and open architecture of AI-RAN and O-RAN, the 6G network provider is expected to have much freedom in providing its communication and in-network compute resource to the 6G service providers.
In such a vein, the CAMARA project \cite{CAMARA2026} and GSMA Open Gateway \cite{GSMA2026} envision that the network and service providers can utilize standardized 6G APIs acting as an external exposure layer, through which service providers can specify per-service SLA requirements and projected traffic profiles (e.g., packet arrival and length distribution), successfully decoupling application-level intents from RAN-level resource management.
The conveyed SLA information encompasses specific QoS targets such as strict latency deadlines and minimum throughput bounds. 
These external API requests could be ingested by the Service Management and Orchestration (SMO) layer in O-RAN, and subsequently flown down to the near-RT RIC via the A1 interface, establishing operational constraints for the network.

Fig. \ref{fig:arch} illustrates our system architecture.
6G APIs deliver service profiles through the SMO layer to the near-RT RIC.
The controling modules are implemented as an RRM xApp on the near-RT RIC, consisting of admission controller and resource allocator.
Then, decision outcomes from the controllers are executed by a compute-enabled gNB to fully serve UEs.

\subsection{Radio and Computational Resources Model}
\label{sec:sysmodel:resources}
\begin{figure}[!t]
    \centering
    \includegraphics[width=0.8\columnwidth]{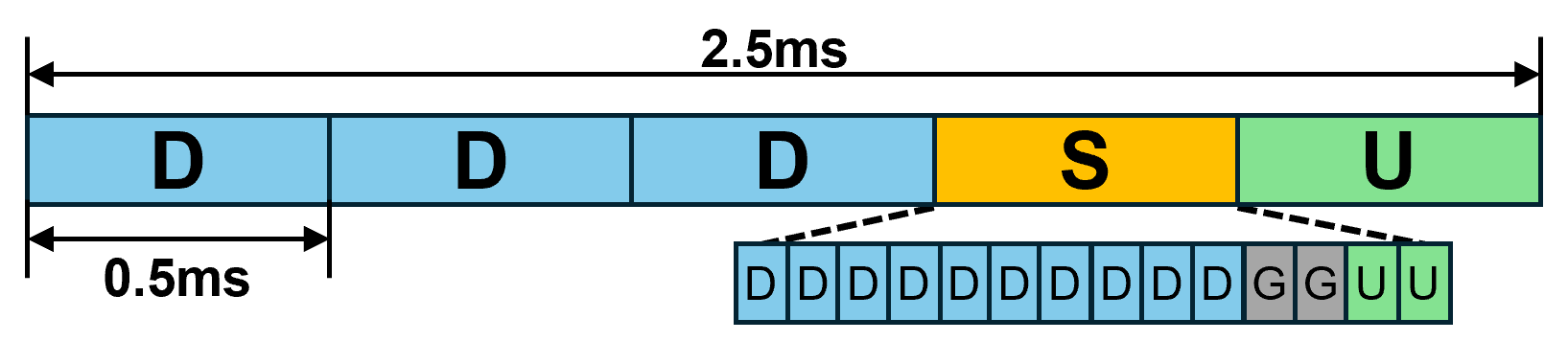}
    \captionsetup{justification=centering}
    \caption{DDDSU slot pattern}
    \label{fig:DDDSU}
\end{figure}

The gNB is assumed to operate with a total channel bandwidth $B$
consisting of $\mathcal{N}$ PRBs,
whose subcarrier spacing (SCS) is 30 kHz and slot duration is 0.5 ms, according to 5G NR numerology $\mu=1$.
We also assume a Time Division Duplex (TDD) configuration of the recurring DDDSU pattern as shown in Fig.~\ref{fig:DDDSU}, where each slot includes 14 symbols  \cite{TS38213}.
%

Next,
the co-located computing platform is assumed to be equipped with $\mathcal{C}$ XPU cores operating at a clock frequency $f_c$
with an efficiency of $\zeta$ (measured in FLOPs per XPU cycle) \cite{IEEETCCN2025},
which are allocatable to individual admitted UEs to process their respective workloads.
Here, an XPU core stands for a basic computing unit of the system consisting of heterogeneous processors like CPU, GPU, NPU, etc.
%
%

To satisfy service requirements, each admitted UE $i$ is assigned a joint resource pair $(n_i, m_i)$, where $n_i (\ge 1)$ denotes the number of allocated PRBs from the radio resources, and $m_i(\ge 1)$ implies the number of assigned cores from the computing resources.
The aggregate allocation over all active UEs should ensure
that the total number of assigned PRBs and XPU cores 
do not exceed their system capacities $\mathcal{N}$ and $\mathcal{C}$, respectively.
The number of UEs that can be concurrently admitted is therefore upper-bounded by 
$N_{\mathrm{UE}}^{\max} = \min(\mathcal{N},\, \mathcal{C})$, providing a ceiling on the admission decision.

\subsection{UE Mobility and related Telemetry Model}
\label{sec:sysmodel:ue}
We consider a set of $N_{\mathrm{UE}}$ candidate UEs distributed within the coverage area of the gNB.
Each UE is assumed to follow the continuous random-walk mobility model.
According to UE mobility, 
the wireless channel between a UE and the gNB undergoes time-varying conditions. 

Dynamic change of channel conditions should be closely monitored to support the near-RT RIC's decision-making process.
To do so, we consider a dynamic closed-loop telemetry pipeline, where the gNB periodically monitors every admitted UE's channel state such as Channel State Information (CSI)---including SINRs and Channel Quality Indicators (CQIs)---as well as the UE's positional updates.
%
Then, such fine-grained channel metrics are synchronously aggregated and reported to the near-RT RIC via the E2 interface at every decision step.

\subsection{Service Classes and SLA Model}
\label{sec:sysmodel:sla}
Each UE belongs to one of $K$ service classes (e.g., Gold, Silver, Bronze when $K=3$), each indexed with $k \in \{1, \ldots, K\}$, with varying level of contracted SLA stringency and service price per second charged to the user.
Specifically, class $k$ is characterized by an SLA threshold $\theta_k \in (0, 1]$ and service charge $p_k$ per unit-time.\footnote{Note that the basic subscription and communication fees are out of scope of this paper's model and not relevant to $p_k$.}
Here, $\theta_k$ implies the probability of satisfying the SLA requirements. 
Also, higher-tier classes feature stricter SLA requirements (i.e., better QoS) at the expense of larger $p_k$ (thus contributing to more revenue). 
Then we have
$N_{\mathrm{UE}} = \sum_{k=1}^{K} N_k$, where $N_k$ is the number of UEs subscribed to class $k$.
Moreover, each admitted UE stays for its random service duration and then depart from the system, while eviction of admitted users is not allowed.

QoS metrics constituting SLA vary widely across service types. 
For instance, 5G eMBB primarily focus on securing high DL (downlink) throughput, while URLLC mandates stringent E2E latency bounds with ultra-high reliability \cite{IEEETCOM2021}.
Immersive services like cloud-based XR and real-time cloud gaming (CG) rendering, however, require
simultaneous satisfaction of multiple KPIs, e.g., 
sustaining tens of Mbps of DL throughput while keeping the motion-to-photon latency less than 20ms, to avoid cyber-sickness \cite{IEEENET2018}. 
Hence, our system model judges SLA satisfaction based on joint fulfilment of DL throughput, UL (uplink) throughput, and E2E delay, 
to accurately capture the diversity of potential 6G applications. 

\subsection{Admission Request and Traffic Model}
\label{sec:sysmodel:traffic}
Time is discretized into decision steps indexed by $t \in \mathbb{N}$, each of which has a duration $\Delta t$ and is belonging to a distinct near-RT RIC control cycle.
At every step, an unadmitted UE independently issues a service admission request to the gNB according to a Poisson process with rate $\Lambda$.\footnote{Accordingly, an unadmitted UE requests admission within a step with probability $1 - e^{-\Lambda \Delta t}$.}
The request rate $\Lambda$ governs the intensity of contention for the shared radio and computing resources: small $\Lambda$ makes the system lightly loaded and renders AC trivial, whereas large $\Lambda$ with indiscriminate granted admissions likely violates the SLAs of already-admitted users.
Since admitted UEs tend to generate bursty traffic until departure after completing their service, the aggregate load on both resource pools fluctuates over time and thus admission and allocation policies must adapt to such time-varying loads. 

In this paper, we adopt XR/CG as a representative real-time service, while our system model and joint AC-RA formulation remain agnostic to the service type.\footnote{Note that for other service types with a different queueing model (e.g., M/G/1), the D/G/1-based part of the delay analysis in Section~\ref{sec:sysmodel:delay_analysis} can be updated accordingly.}
%
Accordingly, we assume that an admitted UE's DL and UL traffic arrivals follow the 3GPP model for XR and CG services \cite{tr38838}.
In both directions, packets arrive periodically---downlink at rate $\lambda_{\mathrm{DL}}$ (reflecting the frame rate of the rendered video stream), and uplink at rate $\lambda_{\mathrm{UL}}$ (carrying pose and control updates).
Also, the packet payload size is modeled as truncated Gaussian with mean $\bar{L}_{\mathrm{DL}}$ and $\bar{L}_{\mathrm{UL}}$ bytes, respectively, reflecting the frame-size evolution due to variable-rate video encoding.


\section{Joint AC-RA Problem Formulation}
\label{sec:prob}
This section derives the per-UE service-level metrics of the considered system and formulates the joint AC and RA problem of maximizing the operator's cumulative revenue.

\subsection{Throughput Analysis}
\label{sec:sysmodel:thruput_analysis}
For a given TDD configuration, let $\Phi_{d}$ denote the number of usable resource elements (REs) per PRB per period (e.g., after excluding DMRS, CSI-RS, etc.) available in direction $d \in \{\mathrm{DL}, \mathrm{UL}\}$, after excluding demodulation reference signals and other overhead.
The gNB's AMC(Adaptive Modulation and Coding) maps a UE's SNR $\Gamma^{d}_i$ to the maximal spectral efficiency $\eta(\Gamma^{d}_i)$ satisfying the target block-error rate.
When UE $i$ is allocated $n_i$ PRBs and $\nu_d$ MIMO spatial layers, the per-UE throughput in direction $d$ averaging over one TDD period $T_p$ (i.e., the duration of DDDSU) is
\begin{equation}
\label{eq:Rid}
R^{d}_{i}
    = \frac{\Phi_d\, n_i\,
            \eta(\Gamma^{d}_i)\, \nu_d}{T_p},
  \qquad d \in \{\mathrm{DL}, \mathrm{UL}\}.
\end{equation}
Since $\Phi_{\mathrm{UL}}$ is much smaller than $\Phi_{\mathrm{DL}}$ under the DL-heavy DDDSU pattern, $R^{\mathrm{UL}}_i$ is markedly smaller than $R^{\mathrm{DL}}_i$. 

\subsection{Delay Analysis}
\label{sec:sysmodel:delay_analysis}
This paper models an admitted UE's E2E delay comprised of an UL stage (for offloading a local task to the edge), edge computation, and a DL stage (for the reception of  computed results).
Hence in the sequel, we derive the communication delay of direction $d$ to model both UL and DL directions, and then combine them with the computation delay. 


\noindent\textbf{Transmission time under preemptive resume.}
Within a given period $T_p$, direction $d$'s uptime $\tau^{\mathrm{on}}_d$ is defined as the duration when its transmission is allowed (e.g., the total duration of DL symbols for $d = \mathrm{DL}$), whereas downtime $\tau^{\mathrm{off}}_d = T_p - \tau^{\mathrm{on}}_d$ denotes the remaining duration when its transmission is not allowed.\footnote{For instance, the DDDSU pattern has $T_p = 2.5$ ms, $\tau^{\mathrm{on}}_{DL} = 1.857$ ms, $\tau^{\mathrm{on}}_{UL} = 0.571$ ms, since the S slot consists of 10 DL symbols, 2 guard symbols, and 2 UL symbols.}
%
Also let
$S_d=L_i^d/R^{d}_i$
denote the nominal transmission time of a packet with direction $d$, where $L_i^d$ is the packet length sent by the source (i.e., UE in UL and gNB in DL).
%
%
The actual total latency $C_d$ for the packet to complete its transmission, however, could be extended beyond $S_d$, due to the limited and intermittent uptimes.\footnote{Note that $R^d_i$ would likely stay quite similar during $\mathbb{E}[C_d]$. With a set of average-sense parameters (as also included in our simulation setup in Section \ref{sec:eval}) such as 3.5GHz n78 band, a coverage radius of 250 m, 15 PRBs, 5.332 bits/RE average SE, and a packet length of 500 kbit, we obtain $\mathbb{E}[C_d] = 13.7$ ms. While this spans about two times the average coherence time of 6.122 ms (at 14 m/s mobility), the actual measured channel variation over the $\mathbb{E}[C_d]$ interval is very marginal, differing only 0.0057 dB on average.}
Specifically, assuming the preemptive-resume discipline,\footnote{The preemptive-resume discipline is realizable by adopting 3GPP Rel.~16/17 non-contiguous slot aggregation, or by fragmenting a long packet in advance.} 
transmission is suspended whenever it encounters a downtime and resumed at the next uptime, and thus we obtain
\begin{equation}
  C_d = S_d + h\,\tau^{\mathrm{off}}_d,
  \quad
  \textrm{if } S_d \in ( r + (h{-}1)\tau^{\mathrm{on}}_d , r + h\,\tau^{\mathrm{on}}_d ],
  \ h \ge 0,
\end{equation}
where
the packet experiences $h$ suspensions, and
$r \sim \mathrm{Uniform}(0, \tau^{\mathrm{on}}_d)$ is the residual uptime at the moment the packet starts its service.

\noindent\textbf{Completion-time moments.}
The mean completion time scales by the inverse of the directional duty cycle such as
\begin{equation}
  \mathbb{E}[C_d] = \frac{\mathbb{E}[S_d]}{\alpha_d},
  \qquad
  \alpha_d \triangleq \frac{\tau^{\mathrm{on}}_d}{T_p} .
  \label{eq:ec1}
\end{equation}
%
Next,
by taking the expectation over $r$ and applying the total expectation for varying $h$, we obtain
\begin{align}
\label{eq:ECd2}
\mathbb{E}[C_d^2] &= 
 \frac{1}{\tau^{\mathrm{on}}_d}
   \int_{0}^{\tau^{\mathrm{on}}_d}
    \sum_{h=1}^{\infty}
     \bigg[
      2h\,\tau^{\mathrm{off}}_d
      \int_{r+(h{-}1)\tau^{\mathrm{on}}_d}^{\,r+h\tau^{\mathrm{on}}_d}
      \! s\, f_{S_d}(s)\, ds \nonumber\\
      &+ h^2 (\tau^{\mathrm{off}}_d)^2
      \int_{r+(h{-}1)\tau^{\mathrm{on}}_d}^{\,r+h\tau^{\mathrm{on}}_d}
      \! f_{S_d}(s)\, ds
     \bigg]\, dr
     + \mathbb{E}[S_d^2] ,
\end{align}
where $f_{S_d}(s)$ is the pdf of $S_d$.\footnote{Note that Eq. \eqref{eq:ECd2} reduces to $\mathbb{E}[S_d^2]$ when $\tau^{\mathrm{off}}_d = 0$.}

\noindent\textbf{Per-direction delay.}
Since we consider XR/CG applications, we assume that packets arrive periodically with rate $\lambda_d$.
Then, we can model each of DL and UL queues as $D/G/1$, whose effective utilization factor $\rho_d$ and service variability $c^2_d$ are given as
\begin{equation}
  \rho_d = \lambda_d\,\mathbb{E}[C_d] \phantom{0} (< 1),
  \qquad
  c^2_d = \frac{\mathbb{E}[C_d^2] - \mathbb{E}[C_d]^2}
               {\mathbb{E}[C_d]^2}.
\end{equation}
With deterministic arrivals, 
Marchal's approximation \cite{marchal1976} gives the mean queue length (in packets) $L^{\mathrm{q}}_d$ as
\begin{equation}
  L^{\mathrm{q}}_d
    \approx
    \frac{\rho_d^4\, c^2_d\,(1 + c^2_d)}
         {2\,(1 - \rho_d)\,(1 + \rho_d^2\, c^2_d)} .
  \label{eq:lq}
\end{equation}
Then, the mean per-direction delay $\bar{T}_d$ is given as the sum of the extra delay incurred when a packet arrives during a downtime and thus awaits until the next uptime, the queueing delay (by Little's law), and the mean transmission time:
\begin{equation}
\label{eq:delay_dir}
\bar{T}_d
    = \underbrace{\frac{(\tau^{\mathrm{off}}_d)^2}{2\,T_p}}_{\text{expected downtime-wait}}
    + \underbrace{\frac{L^{\mathrm{q}}_d}{\lambda_d}}_{\text{queueing}}
    + \underbrace{\mathbb{E}[C_d]}_{\text{transmission}} .
\end{equation}
In particular, the expected downtime-wait term 
can be derived from the downtime probability $\tau_d^{\text{off}}/T_p$ multiplied by the average residual downtime $\tau_d^{\text{off}}/2$.
Note that the mean completion time $\mathbb{E}[C_d]$ accounts for the downtimes encountered \emph{after} service begins, whereas the expected downtime-wait captures the delay before service begins when arriving at a downtime, which are thus disjoint.

\noindent\textbf{Computation delay.}
The offloaded computing workload for the uplink packet of size $L_i^{UL}$ is characterized by the processing density $\kappa$ (in FLOPs per bit) \cite{IEEETCCN2025}.
Then, when $m_i$ cores are allocated to UE $i$, the per-UE computation delay $T_i^{\mathrm{cmp}}$ is formulated as:
\begin{equation}
\label{eq:Ticmp}
T_i^{\mathrm{cmp}} = \frac{L_i^{UL} \kappa}{m_i f_c \zeta} .
\end{equation}

\noindent\textbf{End-to-end delay.}
Finally, the end-to-end delay $T^{\mathrm{e2e}}_i$ is obtained as
\begin{equation}
  T^{\mathrm{e2e}}_i
    = \bar{T}_{\mathrm{UL}} + T_i^{\mathrm{cmp}} + \bar{T}_{\mathrm{DL}} ,
\end{equation}
where $\bar{T}_{\mathrm{UL}}$ and $\bar{T}_{\mathrm{DL}}$ are given by Eq. \eqref{eq:delay_dir} and $T_i^{\mathrm{cmp}}$ is given by Eq. \eqref{eq:Ticmp}.
It is worth noting that
$\bar{T}_{\mathrm{UL}}$ and $\bar{T}_{\mathrm{DL}}$ are functions of $n_i$, while $T_i^{\mathrm{cmp}}$ is a function of $m_i$.
As a result, together with throughput $R^d_i$ in Eq. \eqref{eq:Rid}, this makes all three SLA metrics, i.e., $R^{\mathrm{DL}}_i$, $R^{\mathrm{UL}}_i$, and $T^{\mathrm{e2e}}_i$, as explicit functions of the per-UE allocation $(n_i, m_i)$.

\subsection{Joint AC-RA Optimization Problem Formulation}
\label{sec:problem:joint}
At each decision step $t$, the system executes a joint decision-making process: evaluating binary admission requests for incoming UEs, and subsequently provisioning a two-dimensional RA for each admitted UE.
Let $\mathcal{R}(t)$ denote the set of UEs requesting admission at step $t$, drawn from those not currently admitted.
For each candidate UE $j \in \mathcal{R}(t)$, the admission controller produces a decision $a_j(t) \in \{0, 1\}$, where $a_j(t) = 1$ grants admission and $a_j(t) = 0$ indicates rejection.
To guarantee service continuity, an admitted UE
cannot be interrupted or evicted from the service until its completion.
A rejected UE, however, is permitted to re-initiate its request in subsequent time slots.

Denoting the set of admitted UEs by $\mathcal{A}(t)$, the admitted population evolves dynamically according to
\begin{equation}
  \mathcal{A}(t) = \bigl(\mathcal{A}(t-1) \setminus \mathcal{A}^{-}(t)\bigr)
                   \cup \mathcal{A}^{+}(t),
  \label{eq:active_set}
\end{equation}
where $\mathcal{A}^{+}(t) = \{ j \in \mathcal{R}(t) : a_j(t) = 1 \}$ represents the set of newly admitted UEs, and $\mathcal{A}^{-}(t)$ includes the UEs whose service duration expires at step $t$ and departs.
The resource allocator then assigns each in-service UE $i \in \mathcal{A}(t)$ a radio budget of $n_i(t)$ PRBs and a computing budget of $m_i(t)$ XPU cores, subject to the per-step capacity limits
\begin{equation}
  \sum_{i \in \mathcal{A}(t)} n_i(t) \le \mathcal{N},
  \qquad
  \sum_{i \in \mathcal{A}(t)} m_i(t) \le \mathcal{C}.
  \label{eq:capacity}
\end{equation}


The network operator earns revenue from an admitted UE only when all of its SLA requirements are met.
Let $k_i$ stand for the class of UE $i$ and $(R^{\mathrm{DL}}_{\mathrm{req}}, R^{\mathrm{UL}}_{\mathrm{req}}, T^{\mathrm{e2e}}_{\mathrm{req}})$ stand for the QoS targets given by the service provider through 6G API.
Then, the satisfaction of UE $i$'s SLA at step $t$ is defined as
\begin{equation}
\psi_i(t) \triangleq
 \mathbf{1}_{
  \scalebox{0.85}{$\{
   R^{\mathrm{DL}}_i(t) \ge R^{\mathrm{DL}}_{\mathrm{req}} \phantom{0} \wedge \phantom{0}
   R^{\mathrm{UL}}_i(t) \ge R^{\mathrm{UL}}_{\mathrm{req}} \phantom{0} \wedge \phantom{0}
   T^{\mathrm{e2e}}_i(t) \le T^{\mathrm{e2e}}_{\mathrm{req}}
  \}$}
 }
\end{equation}
where $\mathbf{1}_{\{\cdot\}}$ is the indicator function. Hence, $\psi_i(t)$ becomes 1 if SLA is satisfied, and 0 otherwise.

Every UE in $\mathcal{A}(t)$ with satisfied SLA pays its service charge at the step, and thus the per-step revenue $g(t)$ becomes
\begin{equation}
  g(t) \triangleq \Delta t \sum_{i \in \mathcal{A}(t)} p_{k_i}\,\psi_i(t).
  \label{eq:step_rev}
\end{equation}
and the operator tries to maximize the expected revenue over a horizon of $T$ steps, i.e.,
\begin{equation}
  J \triangleq \sum_{t=1}^{T} g(t).
  \label{eq:obj}
\end{equation}

The joint AC--RA optimization is subject to the resource capacities in Eq.~\eqref{eq:capacity} and per-UE SLA satisfaction during each UE's service duration.
The former requires that the PRB and XPU allocations at every step respect the pool capacities in \eqref{eq:capacity}.
The latter indicates that each admitted UE should meet its contracted service level across the entire interval it is served.
That is, when UE $i$'s service duration spans as $\mathcal{W}_i \subseteq \{t_s,\dots,t_f\}$, we have
\begin{equation}
  \mathbb{E}\!\left[\frac{1}{|\mathcal{W}_i|}
    \sum_{t \in \mathcal{W}_i} \psi_i(t)\right]
    \;\ge\; \theta_{k_i}, \qquad \forall i ,
  \label{eq:sla_con}
\end{equation}
which implies that we appraise the level of SLA satisfaction over the whole service window on the average sense rather than per-step, mainly due to the fact that $\psi_i(t)$ is binary, not probabilistic.
That is, a UE may temporarily fall short of its QoS target at a certain step, even if Eq.~\eqref{eq:sla_con} is met.
%
Therefore, the ultimate feasibility of the condition \eqref{eq:sla_con} is governed 
by how to derive the 
trajectory $\{(n_i(t), m_i(t))\}_{t \in \mathcal{S}_i}$.

Finally, the joint problem is formulated as:
\begin{align}
\label{eq:problem}
\mathbf{P1:}\
 \max_{
  \scalebox{1.25}{$\substack{
   \{a_j(t)\}_{j \in \mathcal{R}(t)},\\
   \{n_i(t),\,m_i(t)\}_{i \in \mathcal{A}(t), t \in \mathcal{S}_i}
  }$}
 } \ & J \\
 \text{subject to} \phantom{0}
  \eqref{eq:capacity}, \eqref{eq:sla_con},\
  a_j(t) \in& \{0,1\},\
  n_i(t),m_i(t) \in \mathbb{Z}_{\ge 1} . \nonumber
 %
\end{align}
%
Unfortunately, {\bf P1} 
is intractable due to the following reasons.
\begin{itemize}
  \item Admission alone offers $2^{|\mathcal{R}(t)|}$ possible admission patterns per step, where each pattern induces a distinct RA problem.
      However, the xApp must return its decision within the near-RT control loop, which introduces a severe challenge to solve the problem in time. 
%
%
  \item Since there exists intrinsic randomness like time-varying channel conditions, 
      whether a UE's SLA can be fulfilled over $\mathcal{W}_i$ remains unknown at the moment of admission.
\end{itemize}

Hence, we address {\bf P1} as a two-level MDP with two RL agents, i.e., AC agent and RA agent, where each level represents a distinct RL agent.
Since the admission decision by the AC agent determines the set of UEs to which resources need to be allocated by the RA agent, 
the two-level hierarchy reflects the causal order of the two decisions. 



\section{O-JARA: O-RAN-centric Joint Admission Control and Resource Allocation}
\label{sec:ojara}
This section proposes O-JARA, which solves \textbf{P1} by decomposing it into 
two coupled MDPs for AC and RA agents,
establishing a sequential order between them within a decision step,
describing their PPO mechanisms, and 
finally explaining how the two agents can operate within the O-RAN framework.

\subsection{MDP Formulation and Learning Method}
\label{sec:mechanism:mdp}

For AC and RA agents,
we denote
their state sets by $\mathcal{S}^{\mathrm{AC}}$ and $\mathcal{S}^{\mathrm{RA}}$, action sets by $\mathcal{U}^{\mathrm{AC}}$ and $\mathcal{U}^{\mathrm{RA}}$, and reward functions by $r^{\mathrm{AC}}_t$ and $r^{\mathrm{RA}}_i(t)$, respectively.
In addition, both agents share the episode horizon of $\mathcal{T}$ steps and a discount factor $\gamma$.
%
The two agents are performed in a sequence: 
the AC agent takes the action first to produce the admission set $\mathcal{A}(t)$,
only after which $\mathcal{S}^{\mathrm{RA}}$ can be constructed for given $\mathcal{A}(t)$.

The two agents are designed with PPO (Proximal Policy Optimization) \cite{arXiv2017}, an on-policy actor--critic method in which the actor parameterizes a stochastic policy and the critic estimates a state-value baseline. 
%
An on-policy approach is uniquely suited for our coupled architecture.
Because the agents train succeedingly, each perceives the other as a dynamic component of the environment: the AC agent determines the RA agent's state space, while the RA agent's decision decides the SLA satisfaction that affects the AC agent's reward.
This mutual dependency induces severe multi-agent non-stationarity, invalidating off-policy replay buffers since historical transitions quickly become obsolete.
By adopting an on-policy method, the agents learn exclusively from trajectories generated by the current joint policy, flushing their rollout (i.e., temporary) buffers after each update.
For this, each agent maintains a fully independent actor-critic network, rollout buffer, and hyperparameter configuration.

\subsection{Admission Control (AC) Agent}
\label{sec:mechanism:ac}

In designing RL for the AC problem, the curse of dimensionality is the most critical hurdle since explicitly enumerating every UE related information or control within the state vector or action vector becomes infeasible with the growing number of UEs.
To address the challenge, we categorize individual admission requests by their pricing tiers, and encode them into class-wise state and action vectors.

\textbf{State:} Let $\mathcal{R}_k(t)\subseteq\mathcal{R}(t)$ and $\mathcal{A}_k(t)\subseteq\mathcal{A}(t)$ denote the class-$k$ subsets of the requesting and the admitted UEs.
In addition, let $\bar{\Gamma}^{\mathcal{X}}$ denote the mean normalized DL SNR over every UE in the UE set $\mathcal{X}$.
At step $t$, the AC agent's state vector $\mathbf{s}^{\mathrm{AC}}_t$ is defined as
\begin{align}
\label{eq:state_vec_AC}
  \mathbf{s}^{\mathrm{AC}}_t = \Bigl[\,
    \tfrac{|\mathcal{R}_1(t)|}{N_{\mathrm{UE}}},
    \ldots,
    \tfrac{|\mathcal{R}_K(t)|}{N_{\mathrm{UE}}},
    \tfrac{|\mathcal{A}_1(t-1)|}{N^{\max}_{\mathrm{UE}}},
    \ldots,
    \tfrac{|\mathcal{A}_K(t-1)|}{N^{\max}_{\mathrm{UE}}},& 
    \tfrac{|\mathcal{A}(t-1)|}{N^{\max}_{\mathrm{UE}}}, \nonumber\\
    \tfrac{\mathcal{N}^{\mathrm{free}}(t-1)}{\mathcal{N}},\;
    \tfrac{\mathcal{C}^{\mathrm{free}}(t-1)}{\mathcal{C}},\;
    \bar{\Gamma}^{\mathcal{R}(t)},\;\bar{\Gamma}^{\mathcal{A}(t-1)},\;
    \bar{u}(t),&\; e_{t-1}\,\Bigr], 
\end{align}
where
$\mathcal{N}^{\mathrm{free}}(t-1)$ and $\mathcal{C}^{\mathrm{free}}(t-1)$ are the number of unused resources at $t-1$,
$\bar{u}(t)$ is the average residual service duration of all in-service UEs at $t$, and
$e_{t-1} = 0.95 \cdot e_{t-2} + 0.05 \cdot \tfrac{\sum_{i \in \mathcal{A}(t-1)} \psi_i(t-1)}{|\mathcal{A}(t-1)|}$ indicates 
how well the system has recently sustained its admitted load. 
%
Variables 
related to current requests and channel measurements are indexed with $t$.
Conversely, variables defining the existing system state
retain the index $t-1$ because the step $t$ admission decision is not yet executed.
%

\textbf{Action:} The action set $\mathcal{U}^{\mathrm{AC}}$ consists of per-class admission ratios $\bm{\beta}(t)=[\beta_1(t),\ldots,\beta_{K}(t)]$, where $\beta_k(t)\in[0,1]$ is the fraction of $|\mathcal{R}_k(t)|$ pending requests of class $k$ that the agent admits at step $t$.
The proposed formulation yields a fixed $K$-dimensional action vector regardless of the number of pending requests.
%
Given $\beta_k(t)$, $\beta_k(t)\cdot |\mathcal{R}_k(t)|$ requests of class $k$ with the highest instantaneous DL SNR are admitted by the RAN, and $\mathcal{A}(t)$ is updated accordingly and passed to the RA agent.

\textbf{Reward:} The AC agent receives its reward $r^{\mathrm{AC}}_t$ evaluated {\it after} the RA agent has allocated resources and the SLA satisfaction of every active UE has been determined, such as
\begin{equation}
  r^{\mathrm{AC}}_t = \frac{\Delta t}{\mathcal{T}}
   \bigg( 
    \sum_{i \in \mathcal{A}(t)} p_{k_i} \psi_i(t)
    -\sum_{i \in \mathcal{A}(t)} p_{k_i} \bigl( 1 - \psi_i(t) \bigr)
   \bigg) . 
  \label{eq:ac_reward}
\end{equation}
That is, each SLA-satisfied UE contributes its class-based service charge to the reward, whereas every unsatisfied UE incurs an equivalent amount of penalty.
The proposed AC reward structure effectively induces the AC agent to admit only those UEs whose SLAs can be supported, effectively discouraging over-admission.
This is especially important because a UE's admission is irreversible until its service completion and thus admitting a UE into unresolvable resource contention squanders resources without yielding revenue. 

\begin{figure*}[!t]
    \centering
    \includegraphics[width=0.8\textwidth]{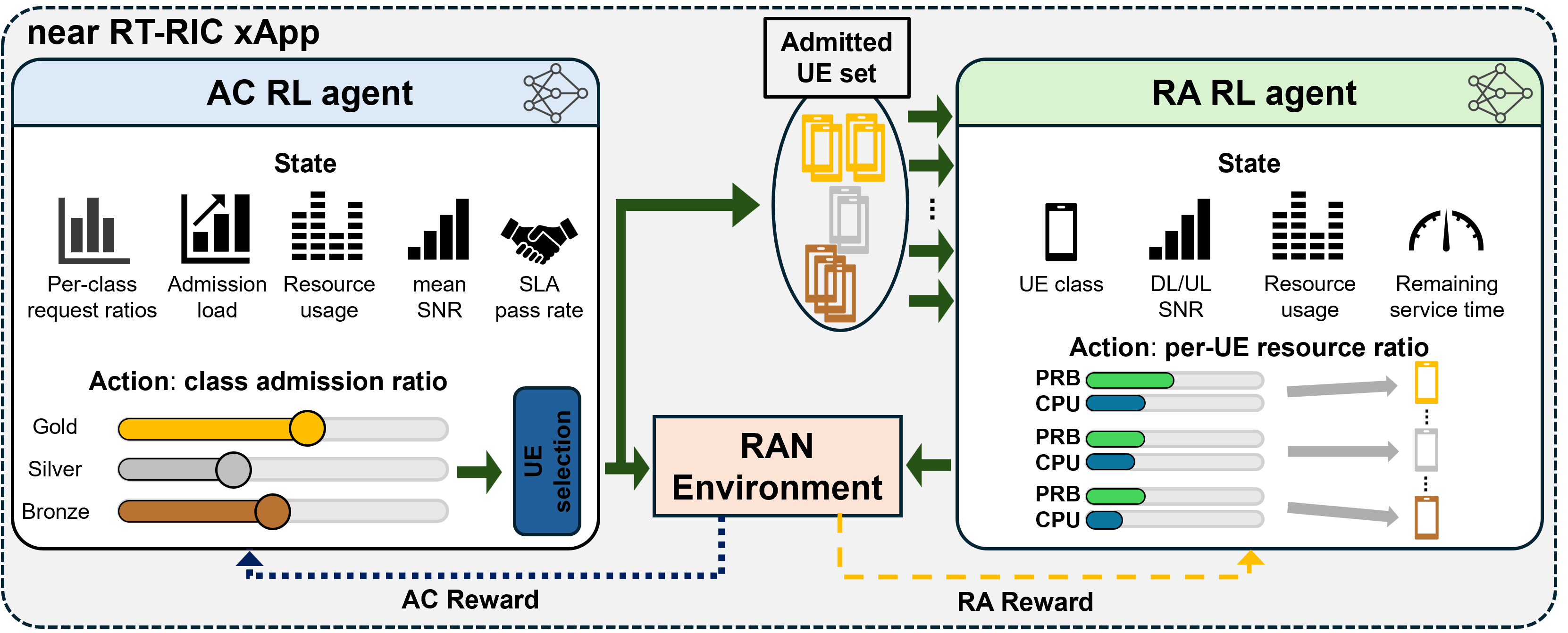}
    \captionsetup{justification=centering}
    \caption{Proposed O-JARA Framework}
    \label{fig:OJARA}
    \vspace{-0.13in}
\end{figure*}

\subsection{Resource Allocation (RA) Agent}
\label{sec:mechanism:ra}

The RA agent allocates PRBs and XPU across the admitted UE set through a single actor that is applied to one UE at a time.
The agent evaluates each admitted UE \emph{independently} with the \emph{same} shared network, producing the action vector from its own state.
Such parameter-sharing across UEs keeps input and output dimensions fixed regardless of $|\mathcal{A}(t)|$.

\textbf{State:} For each active UE $i\in\mathcal{A}(t)$, the RA agent's state vector $\mathbf{s}^{\mathrm{RA}}_{i,t}$ is defined as
\begin{multline}
\mathbf{s}^{\mathrm{RA}}_{i,t} = \Bigl[\,
    k_i,\;
    u_i(t),\;
    \tilde{\Gamma}^{\mathrm{UL}}_i(t),\;
    \tilde{\Gamma}^{\mathrm{DL}}_i(t),\; \\
    \tfrac{\mathcal{N}^{\mathrm{free}}(t)}{\mathcal{N}},\;
    \tfrac{\mathcal{C}^{\mathrm{free}}(t)}{\mathcal{C}},\;
    \tfrac{|\mathcal{A}(t)|}{N^{\max}_{\mathrm{UE}}},\;
    \bar{\Gamma}^{\mathcal{A}(t)}\,\Bigr],
\label{eq:ra_state}
\end{multline}
where $\tilde{\Gamma}^{d}_i(t)$ is the SNR of UE $i$ in direction $d$. 
In Eq.~\eqref{eq:ra_state}, the first four entries are regarding UE $i$ and the last four are about the current RAN status.

As mentioned, the RA agent processes UEs individually to maintain a fixed dimension, at the expense of sacrificing  explicit inter-UE reasoning. 
%
Alternatively, we could stack all active UEs into one matrix and jointly process it, but it should force the matrix row count change at every step 
and thus requires either zero-padding to some of $N^{\max}_{\mathrm{UE}}$ rows or an attention-based network \cite{ICML2019}, leading to high structural complexity.
%
In fact, O-JARA's architectural stability outweighs its sacrifices, thanks to its robust learning with a fixed dimension, maximizing sample efficiency via neural network (NN) parameter sharing across all UE transitions, enforcing clear credit assignment through independent per-UE rewards.

\textbf{Action:} The same actor network is applied to each active UE independently, producing the action vector $\mathbf{a}^{\mathrm{RA}}_{i,t} = (z^{\mathrm{PRB}}_i, z^{\mathrm{XPU}}_i)$ with bounded preference scores $z^{\mathrm{PRB}}_i, z^{\mathrm{XPU}}_i \in (-1,1)$ as its NN output, which prevents any single UE take nearly the entire pool of resources. 
For each resource type $rt \in \{ \mathrm{PRB}, \mathrm{XPU} \}$, the scores of all active UEs are normalized by a softmax function,
\begin{equation}
\phi^{rt}_i(t) = {\exp(z^{rt}_i)} \Big/ { \sum_{j\in\mathcal{A}(t)}\exp(z^{rt}_j) },
\label{eq:ra_softmax}
\end{equation}
giving UE $i$ a fractional share $\phi^{rt}_i(t)$ of the corresponding resource pool.
Then, each UE is allocated with $n_i(t)=\mathcal{N}\cdot\phi^{PRB}_i(t)$ PRBs and $m_i(t)=\mathcal{C}\cdot\phi^{XPU}_i(t)$ XPU cores.

\textbf{Reward:} The RA agent receives per-UE reward $r_i^{RA}(t) = \Delta t\cdot p_{k_i}\cdot \psi_i(t)$, where the SLA satisfaction indicator $\psi_i(t)=1$ only when all SLA requirements (defined in Section~\ref{sec:prob}) are met under the given allocation.
Accordingly, the proposed reward function encourages the RA agent to allocate the exact minimum resources necessary per UE to fulfill its SLA at the current time step.
Furthermore, the weighting factor $p_{k_i}$ acts as a prioritization mechanism, preferring the UEs that can maximize the overall revenue.

\subsection{Proposed O-JARA Framework} 
\label{sec:mechanism:ojara}

Fig.~\ref{fig:OJARA} illustrates sequential decision-making process of the O-JARA framework deployed as an xApp in near-RT RIC.
First, the high-level AC agent determines the admitted UE set based on per-class request ratios and supplementary state data.
The updated admission set directly triggers the RA agent, to assign resources to each admitted UE.
Subsequently, the xApp transmits these hierarchical decisions back to the RAN via O-RAN interfaces to instruct the policy.
Following the execution, the RAN reports the updated network conditions, allowing the environment to compute the per-step SLA satisfaction and total revenue, which are then fed back to each agent as independent reward signals.

Note that 
AC and RA reward formulations are intertwined by design.
SLA violation incurs a penalty under Eq.~\eqref{eq:ac_reward} but yields a zero reward for the RA agent.
This structural distinction is crucial to isolate credit assignment.
Because the RA agent only allocates resources across a fixed set already admitted by the AC agent, it lacks the authority to reject excessive requests.
If the AC agent over-admits UEs beyond the system capacity, certain SLA violations become inevitable regardless of what the RA agent does.
Hence, penalizing the RA agent for such unavoidable failures would inaccurately condition its reward on the AC agent's mis-admission, injecting spurious signals into its policy updates.
Therefore, while the RA agent is rewarded exclusively for its successful allocation policy, the AC agent dictates the admission set size and thus is responsible for system overload.

\section{Performance Evaluation}
\label{sec:eval}

We evaluated O-JARA by simulating a single-cell 5G NR system with co-located computing resources, to model a 6G network.
For radio resources, we assume the n78 band (3.5\,GHz, FR1) with 100\,MHz channel bandwidth spanning 273 PRBs at 30\,kHz subcarrier spacing, among which 180 PRBs are considered to be utilized for a real-time service slice
to model the situation where multiple slices serving diverse objectives coexist. 
In addition, DL and UL transmissions are assumed to adopt four and two MIMO layers, respectively, and
AMC is applied according to 3GPP's MCS table at a 1\% target BLER \cite{ts38214}.
Regarding computing resources, the RAN is assumed to provide 72 XPU cores operating at 2.4\,GHz clock frequency with $\zeta=4$ FLOPs/cycle.
The processing density of the XPU core in gNB is set to $\kappa=2000$ FLOPs/bit.

We also assume UEs randomly move at a uniformly-distributed speed in [8, 20] m/s, within a hex-grid cell of radius 250 m.
Their channel model follows the 3GPP TR~38.901 UMa path-loss model \cite{tr38901}, using which each UE is assigned a fixed LOS or NLOS condition with an equal probability at the start of each episode.

We consider three pricing tiers for 
$N_{\mathrm{UE}}=50$ UEs, with a default uniform class split of $(N_1,N_2,N_3) = (16,17,17)$: Gold ($p_1=10$, $\theta_1=0.95$), Silver ($p_2=5$, $\theta_2=0.90$), and Bronze ($p_3=3$, $\theta_3=0.80$).
All UEs 
share the same SLA targets of $R^{DL}_{i}\geq 30$ Mbps, $R^{UL}_{i}\geq 5$ Mbps, and 
$T^{\mathrm{e2e}}_i\leq 20$ ms.
Moreover, admission requests arrive according to a Poisson process with rate $\Lambda=3$, and
an admitted UE's service duration is uniformly distributed in [2, 5] seconds.

Both RL agents (i.e., AC and RA) are trained jointly from the first episode.
The training process lasts for 600 episodes, with each episode comprising 200 time steps of 100 ms (equivalently, simulated time of 20s).
At the beginning of each episode, UE positions and mobility patterns are re-initialized.
Additionally, individual class assignments are randomized while maintaining the predefined class split setting.

\noindent\textbf{AC agent configuration:}
The AC agent employs a fully connected NN with two hidden layers (64 units each with ReLU activation) and a stochastic actor that outputs per-class admission ratios (thus 3-dimensional). 
PPO hyperparameters are set as follows: discount factor $\gamma = 0.99$, GAE with $\lambda_{\text{GAE}} = 0.8$, clipping threshold $\epsilon_{\text{clip}} = 0.2$, entropy coefficient of $10^{-3}$, learning rate of $10^{-4}$, mini-batch size of 32, and 3 epochs per update.

\noindent\textbf{RA agent configuration:}
The RA agent utilizes more compact architecture with 64 and 32 hidden units with ReLU activation, executed for each in-service UE.
Its hyperparameters are set as $\gamma = 0.99$, $\lambda_{\text{GAE}} = 0.95$, $\epsilon_{\text{clip}} = 0.1$, entropy coefficient of $10^{-2}$, learning rate of $3 \times 10^{-4}$, mini-batch size of 64, and 4 epochs per update.

\noindent\textbf{Baselines:}
To the best of our knowledge, no prior work jointly learns UE admission and radio/computing RA under class-specific SLA.
Hence, we construct baselines by adopting two most similar RL methods: per-request AC RL \cite{IEEETNSM2023} and class-level RA RL 
for RAN slicing \cite{IEEETCCN2022}.
Because neither was designed for the joint problem, each of them is paired with a heuristic complementary method (i.e., RA for \cite{IEEETNSM2023} and AC for \cite{IEEETCCN2022}), yielding the following four baselines
categorized as either rule-based heuristics or single-agent learning. 
\begin{itemize}
\item \textbf{Threshold AC} adopts an occupancy-based threshold admission policy inspired by 3GPP ARP class prioritization \cite{ts23501}, paired with an SNR-proportional scheduler that devotes more resources to high-SNR UEs. Each class is admitted only when system occupancy stays below its class-specific threshold.
\item \textbf{Greedy AC} is a revenue-density heuristic
    that ranks the requesting UEs by price per estimated PRB demand, and admits greedily until the capacity is exhausted, combined with PF scheduling.
\item \textbf{RA-only RL} pairs a greedy admission heuristic with a single-agent DQN performing per-class RA. The agent selects from 25 discrete configurations to partition radio and computing resources across service classes, while intra-class resources are assigned proportionally to the per-UE spectral efficiency.
\item \textbf{AC-only RL} is a PPO based admission agent
    \cite{IEEETNSM2023}, paired with PF scheduling. This baseline learns AC but not RA, thus testing whether learned admission alone suffices to meet per-class SLAs under constrained resources.
\end{itemize}
Note that all the methods are trained with three distinct realization sets (e.g., UE mobility and arrivals), and
their performance
is taken
as the average of the last 100 episodes.

\subsection{Comparison with Baselines}
\label{sec:eval:compare}
\begin{figure}[t]
    \begin{subfigure}{\columnwidth}
    \centering
        \includegraphics[width=\linewidth]{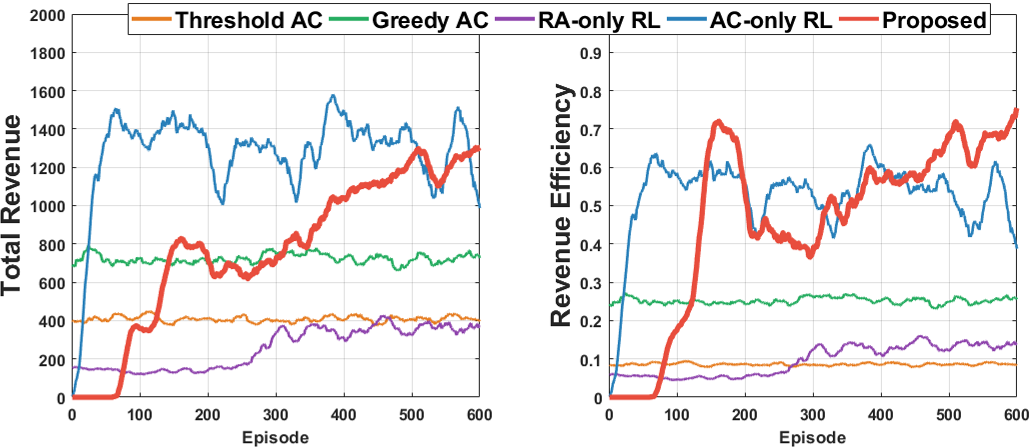}
        \caption{Total revenue (left) and revenue efficiency (right)}
        \label{fig:curves}
    \end{subfigure}
    \begin{subfigure}{\columnwidth}
        \centering
        \includegraphics[width=\linewidth]{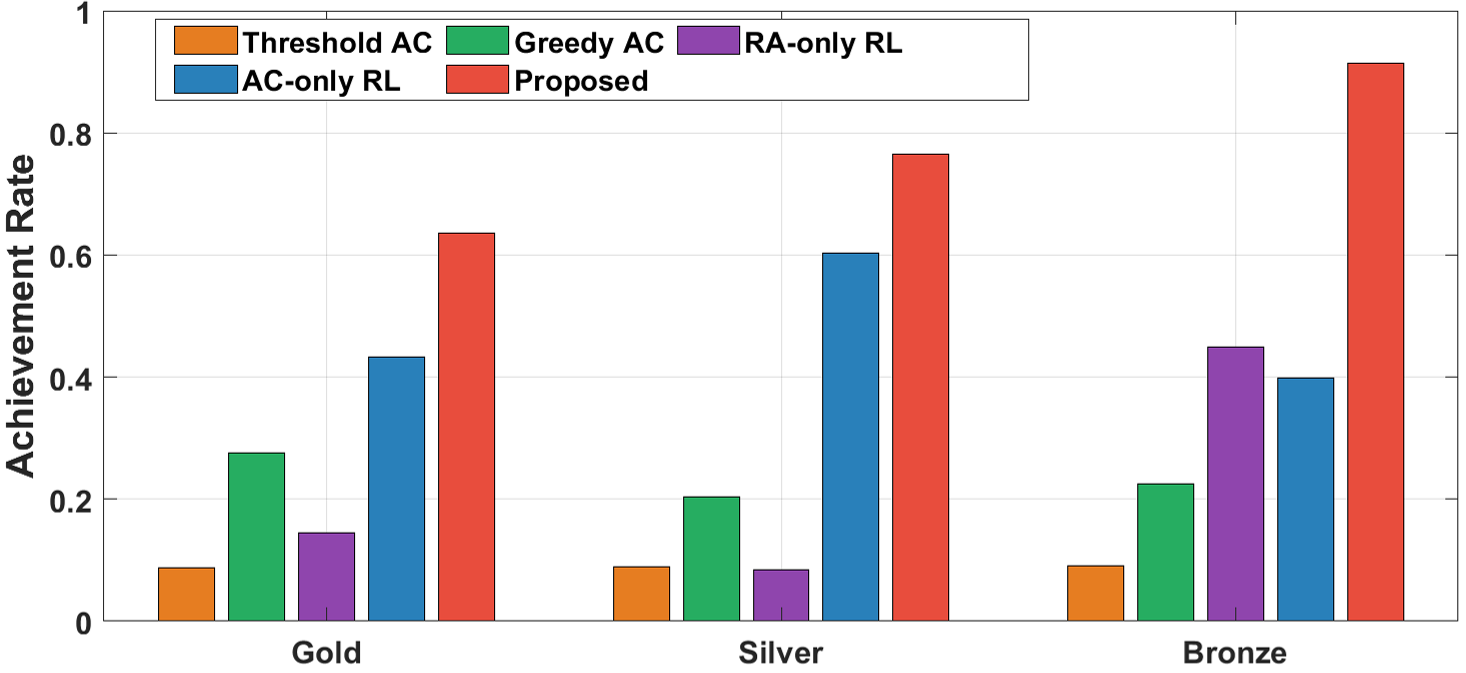}
        \caption{Per-class achievement ratio}
        \label{fig:SLApercent}
    \end{subfigure}
    \centering
    \caption{O-JARA vs. baselines}
    \label{fig:comparison}
    \vspace{-0.1in}
\end{figure}

Fig.~\ref{fig:comparison} presents the comparison results with baselines
in terms of three performance metrics.
First, \textbf{total revenue} is the total earned revenue accrued per episode,
where only the UEs with satisfied SLA are billed.
%
Next, \textbf{revenue efficiency} normalizes the realized revenue by the hypothetical maximum revenue achieved only when all the admitted UEs would have their SLAs satisfied.
Consequently, it quantifies the proportion of admitted and effectively-serviced demand, focusing on admission quality rather than admission volume.
%
Finally, \textbf{per-class achievement ratio} is the fraction of UEs in a given class with their SLA satisfied.
Since the SLA targets are common to all classes but only their thresholds vary, this metric exposes how each method trades the three tiers off against one another. 

Fig.~\ref{fig:curves} (left) shows that \texttt{AC-only RL} is competitive with O-JARA in total revenue due to its aggressive admission policy that exploits transient per-step SLA satisfaction.
O-JARA, however, consistently outperforms the baseline in both revenue efficiency and per-class achievement ratio.
This indicates that optimizing AC alone using only service fee as a reward yields a myopic policy that fails to account for SLA achievement.

Furthermore, non-learning heuristics present the poorest performance.
\texttt{Threshold AC} stagnates at the efficiency of 0.09, meaning that learning-less mechanisms cannot effectively serve the demand. 
Even the strongest non-learning baseline, \texttt{Greedy AC}, plateaus at 0.29 in revenue efficiency because its price-ranked admission overloads the system with Gold-tier UEs that the PF scheduler cannot sustain.

Notably, implementing RL for only one part of the control is insufficient.
\texttt{RA-only RL} yields the lowest efficiency of 0.14 among the learning methods; its greedy admission phase 
overloads the network, creating a structural deficit that the class-level DQN cannot resolve.
Conversely, \texttt{AC-only RL} controls admissions well but cannot dynamically adapt itself when mobility degrades channel conditions, 
leading to severe performance oscillations.
On the contrary, O-JARA stably converts admitted demands into  revenue, being the only method whose performance curve continues to rise and converge.

\subsection{Ablation Study}
\label{sec:eval:ablation}

\begin{table}[t]
\centering
\caption{Ablation study results} 
\label{tab:ablation}
\setlength{\tabcolsep}{4pt}
\renewcommand{\arraystretch}{1.2}
\begin{tabular}{cccccc}
\toprule
\multirow{2}{*}{Method} & \multirow{2}{*}{\makecell{Total \\ revenue}} & \multirow{2}{*}{\makecell{Revenue \\ efficiency}} & \multicolumn{3}{c}{Per-class achievement} \\
\cmidrule(lr){4-6}
                        &                                                 &                       & Gold & Silver & Bronze \\
\midrule
O-JARA (Proposed)            & \textbf{1230} & \textbf{0.68} & \textbf{0.64} & \textbf{0.77} & \textbf{0.91} \\
uniform AC + O-JARA RA & 867           & 0.65          & 0.54          & 0.77          & 0.91 \\
O-JARA AC + PF RA          & 555           & 0.30          & 0.21          & 0.45          & 0.69 \\
\bottomrule
\end{tabular}
\end{table}

To isolate individual component's contributions, we evaluated two architectural ablations as follows.
The \texttt{uniform AC} variant forces the admission agent to apply a uniform admission ratio across all classes despite perceiving per-class states, isolating the benefit of class-differentiated admission.
Meanwhile, the \texttt{O-JARA AC +PF} variant couples O-JARA's trained admission policy with PF scheduler.
Because the admission decisions mirror the O-JARA system, any performance discrepancy explicitly isolates the value of learned RA.

Table~\ref{tab:ablation} shows that both ablations apparently degrade performance.
The \texttt{uniform AC} no longer prioritizes high-value UEs, thus degrades both total revenue and Gold UE's SLA achievement
since
an allocation sufficient for Bronze would cause Gold to fail.
In the meantime, replacing RA RL agent with PF RA causes a sharper performance drop that primarily impacts the Gold tier.
Because PF distributes resources based on channel fairness rather than SLA constraints, it distributes capacity evenly instead of targeting at-risk UEs.
Together, the two ablation studies confirm that satisfying stringent SLAs requires
joint learning of AC (i.e., \emph{which} UEs to serve) and RA (i.e., \emph{how much} resources to allocate).

\subsection{Sensitivity Analysis}
\label{sec:eval:analysis}

\begin{figure}
    \centering
    \includegraphics[width=\columnwidth]{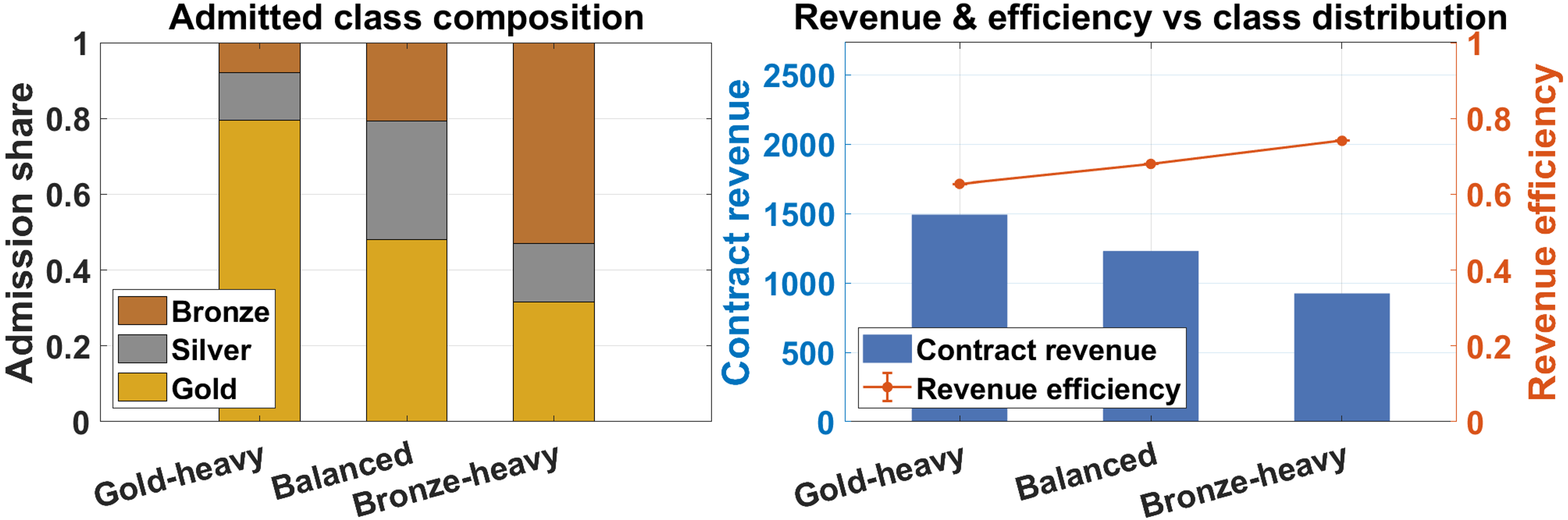}
    \caption{O-JARA under varying UE class distribution}
    \label{fig:classdist}
    \vspace{-0.1in}
\end{figure}

We evaluate O-JARA at a fixed load of $\Lambda=3$ under three 50-UE class split scenarios in terms of $(N_1,N_2,N_3)$: Gold-heavy (30,10,10), balanced (16,17,17), and Bronze-heavy (10,10,30).
Fig.~\ref{fig:classdist} shows that O-JARA autonomously learns how much to admit the highest-priced tier via reward signals, without explicit knowledge of the class split structure.
Across all configurations, Gold-tiered UE admissions significantly outpace their population share (e.g., comprising 20\% of the Bronze-heavy scenario but capturing about 30\% of admissions).
Moreover, total revenue scales monotonically with the availability of Gold UEs, while revenue efficiency changes in the opposite direction.
While the Bronze-heavy case attains the highest efficiency due to its easily-satisfied SLA,
the Gold-heavy setting tries to maximize total revenue by aggressively admitting the stringent Gold-tier UEs but consequently leaving a larger proportion of SLA contracts unfulfilled.

\begin{figure}
    \centering
    \includegraphics[width=\columnwidth]{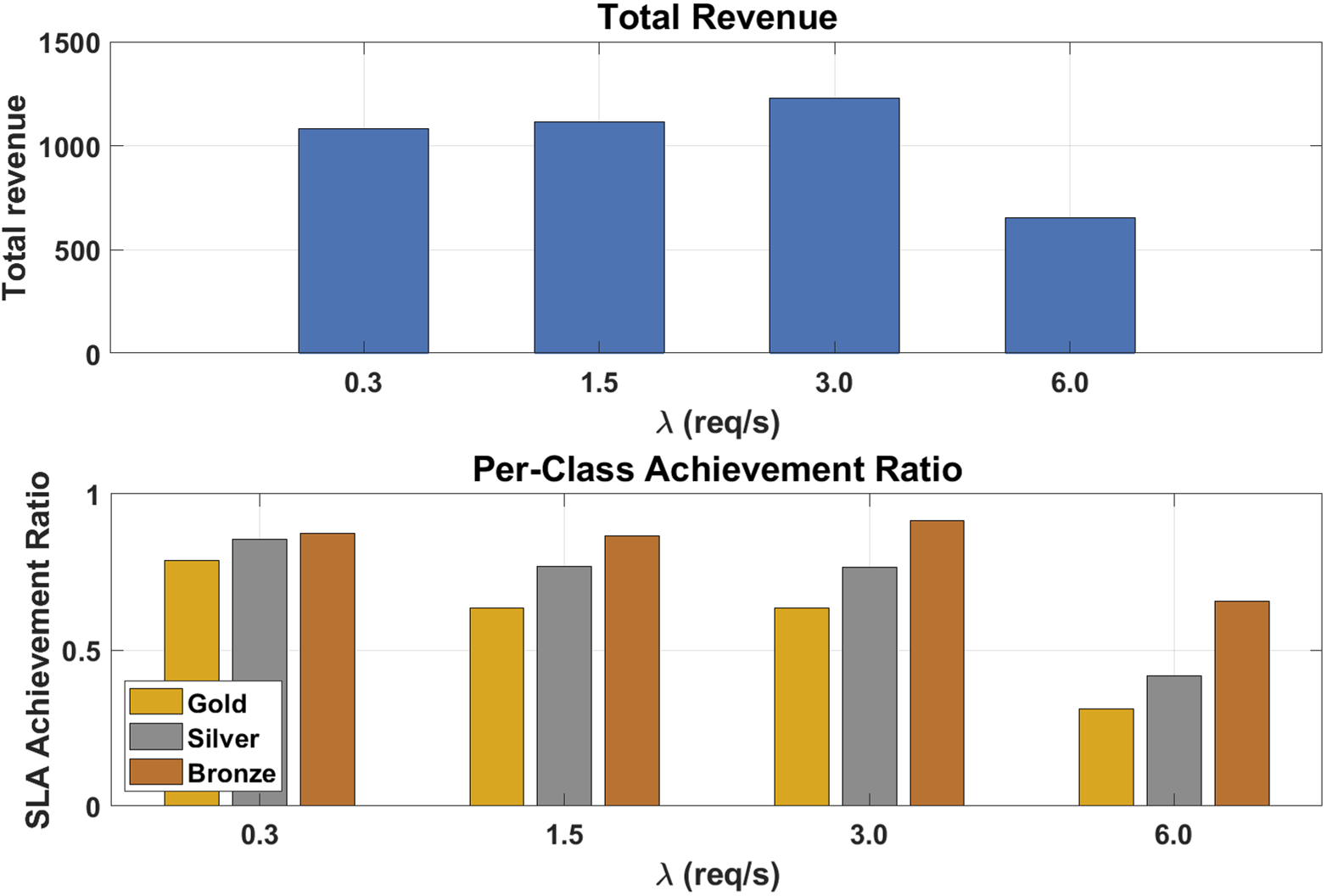}
    \caption{O-JARA performance under varying request rate}
    \label{fig:reqrate}
    \vspace{-0.1in}
\end{figure}

Furthermore, we vary the admission request rate $\Lambda\in\{0.3,1.5,3,6\}$ 
with all other parameters fixed.
As shown in Fig.~\ref{fig:reqrate}, the total revenue earned is stable and comparable for $\Lambda\leq 3$, but drops sharply at $\Lambda=6$.
Under the constrained resource budget, the highest offered load no longer improves outcomes but degrades them.
For $\Lambda\leq 3$, per-class achievement ratios experience only a marginal decline; however, it degrades precipitously under the high load of $\Lambda=6$, demonstrating that over-admission constitutes a severely challenging scenario.

\section{Conclusion}
\label{sec:conclusion}
This paper proposed O-JARA, a novel joint AC and RA mechanism to address the challenge of guaranteeing user-centric QoS in emerging 6G networks.
Recognizing inherently coupled AC and RA, O-JARA employs a high-level AC agent to control per-class admission ratios and a low-level RA agent to allocate per-user radio and computing resources.
Via the proposed per-class AC, O-JARA effectively circumvents the curse of dimensionality, while it also resolves the fundamental credit assignment problem by assigning a structurally distinct reward to each agent.
Then, our extensive simulations and ablation studies demonstrated the superiority of the proposed framework.
%
%
As future work, we will implement O-JARA as an xApp to run by near-RT RIC on our physical O-RAN testbed, to evaluate it in a real environment.


\bibliographystyle{IEEEtran}
\bibliography{references}

\end{document}